\documentclass[letterpaper,10pt,conference]{ieeeconf}
\IEEEoverridecommandlockouts
\usepackage[T1]{fontenc}
\usepackage{amsmath,amssymb}

\usepackage{cite,stfloats,graphicx}
\usepackage[hidelinks]{hyperref}
\usepackage[per-mode=fraction]{siunitx}
\usepackage[none]{hyphenat}
\usepackage{glossaries}
\glsdisablehyper
\usepackage{booktabs,pgf}
\let\includegraphics\pgfimage
\newcommand{\reg}{\textsuperscript{\textregistered}}

\newcommand{\fallbackGateway}{\textit{Fallback Gateway}}
\newcommand{\planningInput}{\textit{Planning Input}}
\newcommand{\planningContext}{\textit{Planning Context}}
\newcommand{\primarySystem}{\textit{Primary System}}
\newcommand{\fallbackSystem}{\textit{Fallback System}}
\newcommand{\supervisor}{\textit{Supervisor}}
\newcommand{\mrmactive}{\textit{MRM Active}}

\newacronym{ad}{AD}{Autonomous Driving}
\newacronym{aw}{AW}{Autoware}
\newacronym{hpc}{HPC}{High-Performance Computer}
\newacronym{rtu}{RTU}{Real-Time Unit}
\newacronym{rtos}{RTOS}{Real-Time Operating System}
\newacronym{asil}{ASIL}{Automotive Safety Integrity Level}
\newacronym{ov}{OV}{Online Verification}
\newacronym{ros2}{ROS~2}{Robot Operating System 2}
\newacronym{dds}{DDS}{Data Distribution Service}
\newacronym{ddt}{DDT}{Dynamic Driving Task}
\newacronym{mrm}{MRM}{Minimal Risk Maneuver}
\newacronym{mrc}{MRC}{Minimal Risk Condition}
\newacronym{estop}{E-Stop}{Emergency Stop}
\newacronym{mad}{MAD}{Mean Absolute Deviation}
\newacronym{odd}{ODD}{Operational Design Domain}
\newacronym{sbmp}{SBMP}{sampling-based motion planning}
\newacronym{wcet}{WCET}{Worst-Case Execution Time}

\title{\LARGE \bf
Real-Time Minimal Risk Maneuver Planning for\\ Autonomous Driving on Embedded Hardware
}
\author{Korbinian Moller, Lucas Jürgens, Marvin Seegert, Johannes Betz\thanks{K. Moller, L. Jürgens, M. Seegert, and J. Betz are with the Professorship of Autonomous Vehicle Systems, TUM School of Engineering and Design, Technical University of Munich, 85748 Garching, Germany; Munich Institute of Robotics and Machine Intelligence (MIRMI).}}

\begin{document}
\AddToHookNext{shipout/foreground}{
  \put(54,-776){\fbox{\parbox[b]{\dimexpr\textwidth-2\fboxsep-2\fboxrule\relax}{\footnotesize
    \textcopyright~2026 IEEE. Personal use of this material is permitted. Permission from IEEE must be obtained for all other uses, in any current or future media, including reprinting/republishing this material for advertising or promotional purposes, creating new collective works, for resale or redistribution to servers or lists, or reuse of any copyrighted component of this work in other works.}}}
}
\maketitle

\begin{abstract}
Runtime failures in motion planning pipelines remain a critical challenge for the safe operation of the \gls{ad} system. While runtime safeguarding and \gls{ov} approaches can detect invalid or missing planning outputs, they typically remain passive and do not provide an active response once a fault is detected. This paper presents an embedded backup planning system that combines runtime supervision with active \gls{mrm} planning. The proposed system executes independently of the nominal \gls{ad} stack on dedicated embedded hardware running a \gls{rtos}. A Supervisor continuously monitors incoming trajectories and detects invalid outputs or timing violations. Upon fault detection, a sampling-based fallback planner generates a safe maneuver. Our system is integrated into a state-of-the-art open-source \gls{ad} framework based on \acrshort{ros2}. Experimental results demonstrate reliable execution of safety-oriented \glspl{mrm}, including controlled evasive maneuvers, with minimal execution-time jitter and a bounded worst-case planning runtime on embedded real-time hardware.
\end{abstract}

\section{Introduction}
\label{sec:introduction}
Ensuring safe operation of \acrfull{ad} systems requires not only advanced motion planning algorithms for nominal driving, but also robust mechanisms to handle failures and degraded system states. Modern \gls{ad} software stacks rely on complex pipelines for perception, prediction, and planning, typically executed on a \gls{hpc}. While such systems can achieve high performance under nominal conditions, their behavior under failures, such as invalid planning outputs, missed deadlines, or system outages, remains a challenge.

To address these challenges, runtime safeguarding concepts~\cite{Stahl2020OnlineVerification, Pek2021, Moller2025Safeguarding} have been proposed, where an independent \supervisor{} monitors the outputs of a potentially nondeterministic algorithm before execution. Such approaches enable architectural separation and \gls{asil} decomposition in accordance with ISO~26262~\cite{ISO26262}, by supervising uncertified components at runtime. However, existing safeguarding frameworks often remain passive~\cite{Stahl2020OnlineVerification, Moller2025Safeguarding}. While they detect unsafe or missing trajectories, they do not define how the system should respond once a fault is detected. As a result, vehicle controllability in failure situations is left unspecified or delegated to low-level backup mechanisms, for example, an \gls{estop}.
At the same time, recent research has shown that lightweight, \gls{sbmp} can be executed deterministically on automotive-grade embedded hardware~\cite{Moller2026EmbeddedFrenetix}. While such approaches are not designed to replace high-performance nominal planners in complex traffic scenarios, they exhibit properties that are highly desirable for safety-critical fallback behavior: bounded execution time, predictable resource usage, and the ability to rapidly generate feasible maneuvers under strict real-time constraints. These properties make \gls{sbmp} approaches particularly suitable for generating \glspl{mrm} in failure situations, where reliability and determinism are more important than global optimality.

In this work, we present a real-time \fallbackSystem{} that integrates runtime supervision with active \gls{mrm} planning, as part of our envisioned long-term target architecture (\autoref{fig:architecture_conceptual}). Our proposed system executes entirely on a dedicated \gls{rtu} running an \gls{rtos} and operates independently of the main \gls{ad} stack. Upon detection of a failure or an unsafe trajectory, the system transitions to our \gls{mrm} planner to execute a safe fallback maneuver that brings the vehicle into a \gls{mrc}. Our proposed concept is integrated into an open-source \gls{ad} framework, enabling realistic system-level evaluation. The main contributions of this paper are summarized as follows:

\begin{figure}[!tb]
    \centering
    \includegraphics{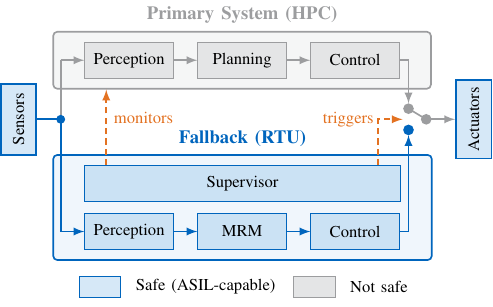}\space{}
    \vspace{-4mm}
    \caption{Envisioned fail-operational architecture. A \primarySystem{} executes nominal driving, while an independent \fallbackSystem{} on a dedicated \gls{rtu} monitors the \primarySystem{} and can take over control when necessary. The figure illustrates the targeted long-term architecture for safe \gls{ad}.}
    \label{fig:architecture_conceptual}
\end{figure}

\begin{itemize}
    \item A fallback architecture that combines supervision and active \gls{mrm} generation on a dedicated \gls{rtu}, operating independently of the primary \gls{ad} stack.
    \item A sampling-based \gls{mrm} planner operating within a task-specific \planningContext{}, enabling deterministic real-time planning on resource-constrained hardware.
    \item A comprehensive evaluation of our \fallbackSystem{} within a state-of-the-art open-source \gls{ad} framework.
\end{itemize}

\section{Related Work}
\label{sec:relatedwork}

With increasing levels of vehicle automation~\cite{SAEJ3016}, the responsibility for the \gls{ddt} fallback shifts from the human driver to the \gls{ad} system~\cite{Hanselaar2024}. In particular, at SAE Level~4 and above, no human fallback within the \gls{odd} is assumed, and the system must bring the vehicle into a \gls{mrc} if the \gls{ddt} cannot be continued. This requirement is formalized in ISO~23793-1~\cite{ISO23793} and complements the functional safety requirements defined in ISO~26262~\cite{ISO26262} as well as the safety of the intended functionality addressed in ISO~21448~\cite{ISO21448}. Consequently, system architectures must be designed such that safety can be maintained not only during nominal operation, but also under degraded or faulty conditions.

At the same time, modern \gls{ad} stacks increasingly rely on complex, often learning-based modules~\cite{Kuznietsov2024, Chib2024, Genin2023}. As formal verification~\cite{ShalevShwartz2017, Krook2019} or statistical testing alone~\cite{Winner2018} is insufficient to guarantee safety for those systems, \gls{ov} concepts have emerged as a promising solution~\cite{Pek2021, Mandrioli2022}. In particular, ASIL decomposition architectures separate complex and nondeterministic components from a simpler, high-integrity \supervisor{} that verifies their outputs before execution~\cite{ISO26262, Stahl2020OnlineVerification, Moller2025Safeguarding}. Such concepts enable certification of safety-critical functionality even when parts of the nominal stack remain uncertified~\cite{ISO26262}.

Detecting a violation alone, however, is insufficient. In the absence of a valid nominal trajectory, the system must actively generate a fallback maneuver that brings the vehicle into a \gls{mrc}~\cite{ISO23793}. While a full \gls{estop} may be appropriate in some failure cases, it is often not the safest option~\cite{Hanselaar2022}. Instead, controlled in-lane stops or evasive maneuvers followed by a safe stop may be required to minimize overall risk~\cite{ISO23793, Yu2019, RodriguezArozamena2025, Arab2025, Svensson2018}. Consequently, a dedicated motion planning capability that remains operational under degraded conditions and satisfies strict timing constraints is required.

A variety of planning approaches for emergency and fallback maneuvers have been proposed. Optimization-based formulations compute safe-stop trajectories toward predefined stopping locations using optimal control techniques~\cite{Svensson2018}. Search-based planners, including hybrid A* and graph-based methods, have been adapted to generate \glspl{mrm} under kinematic and environmental constraints~\cite{Wang2020, Tong2022}. Formal safety verification methods extend these approaches by incorporating reachability analysis or safety envelopes to provide provable guarantees of collision avoidance~\cite {Arab2025, Krook2019}. Sampling-based methods constitute another widely used paradigm in trajectory planning~\cite{Werling2010, Frenetix2024, Kim2025}. They generate a finite set of candidate trajectories by sampling around the current vehicle state. A key advantage is that computational effort can be directly bounded by limiting the number of samples, allowing explicit control over runtime~\cite{Moller2026EmbeddedFrenetix}. Moreover, instead of yielding a binary feasible/infeasible decision, sampling-based planners provide multiple maneuver alternatives from which a suitable fallback can be selected.
Despite these advances, explicit consideration of real-time constraints remains limited~\cite{Moller2026EmbeddedFrenetix}. In the context of safety-critical fallback execution, real-time capability does not merely imply low average runtime, but the guarantee that trajectory generation completes within a predefined \gls{wcet} under all relevant operating conditions~\cite{Buttazzo2024}. Furthermore, architectural isolation and deterministic scheduling are essential to ensure that fallback functionality remains operational even if the primary \gls{ad} stack fails. Most existing approaches are evaluated on PC-class or \gls{hpc} platforms and do not address deployment on automotive-grade embedded real-time hardware with constrained computational resources.

To the best of our knowledge, an integrated system that combines runtime supervision and active \gls{mrm} planning on a dedicated embedded real-time platform has not yet been demonstrated within an open-source \gls{ad} framework.

\section{Methodology}
\label{sec:method}

\begin{figure}[hb]
    \centering
    \includegraphics{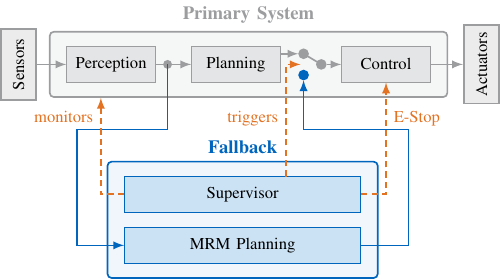}\space{}
    \vspace{-6mm}
    \caption{Simplified architecture derived from the envisioned system architecture (\autoref{fig:architecture_conceptual}). Perception data flows from the \primarySystem{} to the \fallbackSystem{}, which outputs trajectories to the arbitration. The arbitration is located within the \primarySystem{} as a software-based component. Solid arrows indicate data flow; dashed orange arrows represent monitoring, trigger, and \acrfull{estop} signals from the \supervisor{}.}
    \label{fig:architecture_prototype}
\end{figure}

To address the limitations highlighted in the previous section, we propose a real-time \fallbackSystem{} that combines runtime supervision with active \gls{mrm} planning on a dedicated \gls{rtu}. By separating the fallback functionality from the primary \gls{ad} stack and executing it on an embedded \gls{rtu} running an \gls{rtos}, our proposed approach explicitly accounts for execution timing, platform isolation, and deterministic behavior. This enables reliable fallback responses even under degraded or failure conditions of the \primarySystem{}. In contrast to the long-term conceptual architecture (\autoref{fig:architecture_conceptual}), which depicts a fully redundant \fallbackSystem{}, we focus on the concrete prototype system architecture shown in \autoref{fig:architecture_prototype}.
In the implemented prototype, the scope of safeguarding is limited to the motion planning component of the \primarySystem{}. Perception, localization, and control remain exclusively part of the \primarySystem{} and are not replicated on the \fallbackSystem.

\begin{figure*}[!tb]
    \centering
    \includegraphics{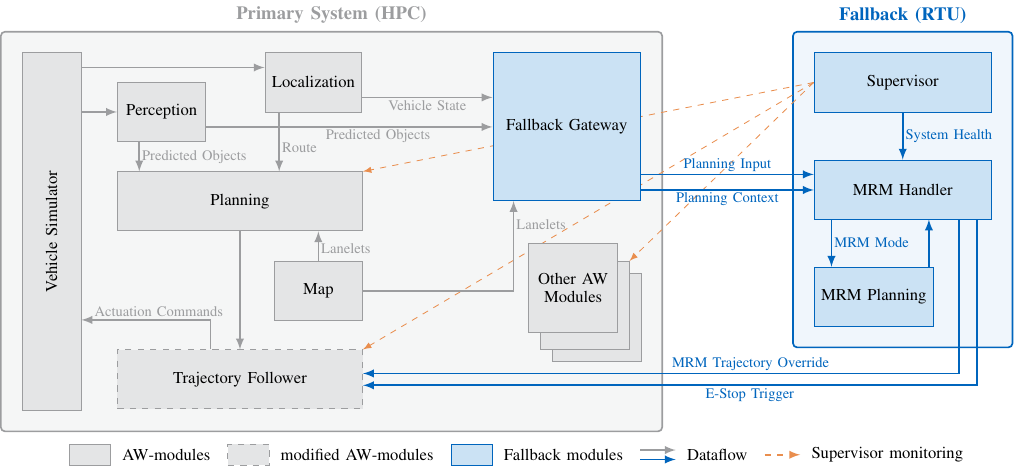}\space{}
    \vspace{-4mm}
    \caption{Detailed architecture showing the \primarySystem~with \gls{aw} modules and the \fallbackSystem~on the \gls{rtu}. Gray modules are existing \gls{aw} components, with dashed borders indicating modifications. Blue modules are additional safeguarding modules realized in this work. The \fallbackGateway~aggregates \gls{aw} data for the \fallbackSystem, which contains the \supervisor, \gls{mrm} Handler, and \gls{mrm} Planning components.}
    \label{fig:methodology}
\end{figure*}

\autoref{fig:methodology} illustrates the implemented architecture and the interaction between the \primarySystem{} (realized by the open-source \gls{aw} stack in this work) and our \fallbackSystem{}, with newly introduced components highlighted in blue.

\subsection{Fallback Gateway and Planning Context}
\label{subsec:fallbackGateway}

The \fallbackGateway{} forms the interface between the primary \gls{ad} stack and the \fallbackSystem{}. Its purpose is to aggregate information available on the \primarySystem{} and transform it into a task-specific representation that enables resource-efficient planning on the \gls{rtu}. To this end, the \fallbackGateway{} constructs two complementary data structures: a dynamic \planningInput{} and a static \planningContext. This explicit separation allows the \fallbackSystem{} to operate autonomously once a maneuver is triggered, while reducing communication overhead and computational complexity on the \gls{rtu}.

The \planningInput{} captures state-dependent information that changes at runtime and must be updated at each planning cycle. It is defined as:
\begin{equation}
    \mathcal{P}_{\mathrm{inp}} = \{ x_k, v_k, a_k,\theta_k, \mathcal{O}_k \},
\end{equation}
where $x_k \in \mathbb{R}^2$, $v_k \in \mathbb{R}$, $a_k \in \mathbb{R}$, and $\theta_k \in \mathbb{R}$ denote the vehicle position, velocity, acceleration, and orientation at planning cycle $k$. $\mathcal{O}_k$ represents the set of predicted objects. The \planningInput{} provides the initial conditions for fallback trajectory generation and is forwarded to the \fallbackSystem{} at the rate $T_\mathrm{inp}=\SI{500}{\milli\second}$ in the current configuration.
In contrast, the \planningContext{} encodes the static road geometry required for the execution of the \gls{mrm} and is updated at a lower frequency with currently $T_\mathrm{ctx}=\SI{2000}{\milli\second}$. The road network is represented using a lanelet-based abstraction~\cite{Bender2014}. Let $\mathcal{L}$ denote the set of all lanelets in the map, where each lanelet $\ell_i \in \mathcal{L}$ is defined by its left boundary $\mathbf{b}_{i}^{\mathrm{L}}$, right boundary $\mathbf{b}_{i}^{\mathrm{R}}$, and a set of constraints $\mathcal{C}_{i}$, which encodes semantic and regulatory properties such as road type or maximum permissible velocity.
\begin{equation}
    \ell_i = \{ \mathbf{b}_{i}^{\mathrm{L}}, \mathbf{b}_{i}^{\mathrm{R}}, \mathcal{C}_{i} \}
\end{equation}

\begin{figure}[!ht]
    \centering
    \includegraphics{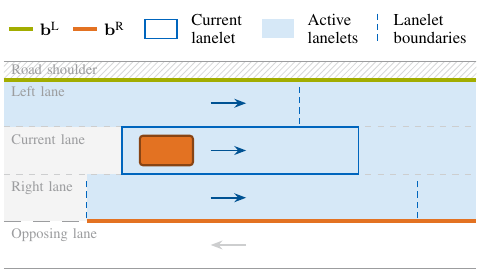}\space{}
    \vspace{-2mm}
    \caption{Road boundary extraction from expanded drivable lanes. The current lanelet alone provides insufficient lateral coverage for evasive maneuvers and lane changes. Expanding to all drivable lanes enables extraction of $\mathbf{b}^{\text{L}}$ and $\mathbf{b}^{\text{R}}$, which define the corridor for \gls{mrm} trajectory planning.}
    \label{fig:context_drivable_lanes}
\end{figure}

For fallback planning, the \fallbackGateway{} derives a reduced set of active lanelets from the map based on the planned route of the \primarySystem{}, as illustrated in \autoref{fig:context_drivable_lanes}.
Starting from the current lanelet, all reachable lanelets along the route within predefined look-ahead and look-back distances are considered active. In addition to the route-aligned lanelets, adjacent lanelets in the same driving direction are included to enable evasive maneuvers and lane changes. Based on the resulting set of active lanelets, the \fallbackGateway{} constructs the task-specific \planningContext{}:
\begin{equation}
    \mathcal{P}_{\mathrm{ctx}} = \{ \Gamma, \mathbf{b}^{\mathrm{L}}, \mathbf{b}^{\mathrm{R}} \},
\end{equation}
where $\Gamma$ denotes a reference path serving as the centerline for Frenet-frame planning~\cite{Werling2010}, and $\mathbf{b}^{\mathrm{L}}$ and $\mathbf{b}^{\mathrm{R}}$ represent the left and right boundaries of the drivable corridor. The drivable area boundaries $\mathbf{b}^{\mathrm{L}}$ and $\mathbf{b}^{\mathrm{R}}$ are obtained by aggregating the outermost boundaries of all active lanelets. This aggregation ensures that the resulting corridor provides sufficient lateral coverage not only for in-lane stopping maneuvers, but also for evasive maneuvers that temporarily leave the current lane.

By constructing the \planningContext{} in this manner, the \fallbackSystem{} becomes less dependent on the exact nominal route while remaining fully decoupled from the global map representation. This abstraction enables resource-efficient fallback planning and allows safe maneuvers to be generated even when the \primarySystem{} becomes completely unavailable during \gls{mrm} execution.

\subsection{MRM-Handler and Supervision}
\label{subsec:handlerAndSupervision}

\begin{figure*}[!tb]
    \centering
    \includegraphics{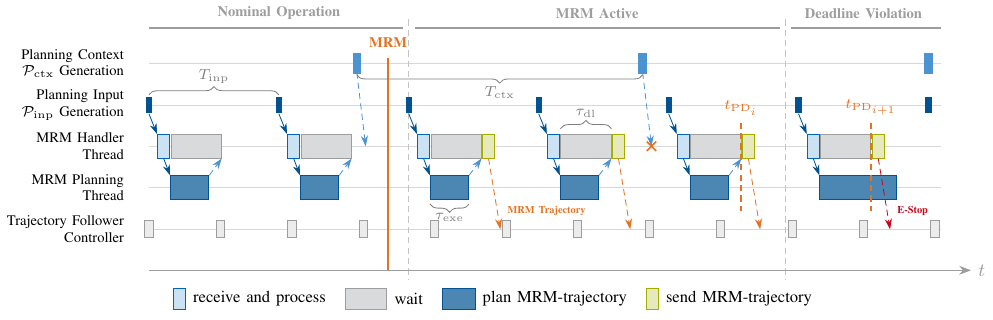}\space{}
    \vspace{-4mm}
    \caption{Schematic timing diagram illustrating the \gls{mrm} execution mechanism with deadline-based fault detection. Each \planningInput~arrival triggers a planning cycle. The \gls{mrm} Handler waits for the configurable deadline $\tau_\mathrm{dl}$ before forwarding the trajectory. The orange cross indicates that \planningContext~updates received after the \gls{mrm} trigger are ignored. If the \gls{mrm} Planning exceeds $\tau_\mathrm{dl}$, an \gls{estop} is triggered instead of a trajectory output.}
    \label{fig:mrm_timing}
\end{figure*}

The \gls{mrm} Handler constitutes the central execution and decision-making component within the \fallbackSystem. Its primary responsibility is to orchestrate the transition from nominal operation to active fallback behavior and to ensure that the execution of an \gls{mrm} satisfies predefined safety and timing constraints. In contrast to the \supervisor, which focuses on fault detection, the \gls{mrm} Handler governs how and when fallback trajectories are enforced.

Communication between the \primarySystem~and the \fallbackSystem~is realized using standard \acrshort{ros2} middleware based on \gls{dds}. This design choice enables direct integration into existing \gls{ad} software stacks without requiring interface adaptations. To minimize system complexity on the \gls{rtu}, the \fallbackSystem~does not rely on a full \acrshort{ros2} executor. While this communication setup does not provide real-time guarantees, it is sufficient for the prototypical implementation and allows the core execution logic of the \gls{mrm} Handler to be evaluated independently.

The execution model of the \gls{mrm} Handler is illustrated in \autoref{fig:mrm_timing}. During nominal operation, the handler receives the \planningInput{} $\mathcal{P}_\mathrm{inp}$ periodically with period $T_{\mathrm{inp}}$ and stores the most recent \planningContext{} $\mathcal{P}_\mathrm{ctx}$. Each arrival of a new $\mathcal{P}_\mathrm{inp}$ triggers a planning cycle in the \gls{mrm} Planning module. Upon detection of a fault by the \supervisor, the system transitions into the \mrmactive{} mode. From this point on, the \gls{mrm} Handler enforces fallback behavior by overriding the nominal planning output with \gls{mrm} trajectories.

To decouple system behavior from the potentially varying runtime $\tau_\mathrm{exe}$ of the underlying planner (\autoref{subsec:planning}), the \gls{mrm} Handler employs a deadline-based execution strategy. For each planning cycle, the handler waits for a predefined deadline $\tau_{\mathrm{dl}}$ before forwarding a trajectory to the trajectory follower. If a valid \gls{mrm} trajectory is available within this time budget, it is forwarded for execution. If the deadline is exceeded or no valid trajectory can be generated, the event is treated as a planner fault and an \gls{estop}, which is executed by the trajectory follower, is triggered instead. This mechanism enforces a bounded \gls{wcet} for fallback planning at the system level, independent of the actual runtime behavior of the planner.

Once an \gls{mrm} is triggered, the \planningContext{} is frozen on the \fallbackSystem{}. Any updates received after the trigger event are ignored, as indicated in \autoref{fig:mrm_timing}. This design choice reflects the assumption that the \primarySystem{} may become unavailable during fallback execution and guarantees trajectory consistency across planning cycles. At the same time, continuous replanning is maintained by incorporating the most recent \planningInput{}, allowing the fallback planner to adapt to updated vehicle states and obstacle positions throughout the maneuver.

Fault detection is performed by the \supervisor{}, which reports violations to the \gls{mrm} Handler and triggers the transition to \mrmactive{}. The design of the \supervisor{} is inspired by existing runtime safeguarding concepts~\cite{Stahl2020OnlineVerification,Moller2025Safeguarding}, but optimized for execution on resource-constrained hardware. Rather than performing exhaustive system checks, the \supervisor{} focuses on safety-relevant conditions that require immediate fallback behavior. In our concept, the \supervisor{} performs trajectory-based validation. This includes monitoring the time elapsed since the last received trajectory to detect planning timeouts, as well as validating incoming trajectories against kinematic feasibility and collision constraints. Boundary violations with respect to the \planningContext{} and intersections with obstacle geometries are detected using lightweight geometric checks. These checks are chosen to remain applicable to both classical and machine learning-based planners, for which formal safety guarantees are often difficult to provide.
The focus of this work is not the exhaustive enumeration of all possible trigger conditions, but the demonstration of a system architecture that enables reliable and deterministic fallback execution once such conditions are detected. More comprehensive supervisory strategies and additional trigger criteria can be incorporated following existing work~\cite{Stahl2020OnlineVerification, Moller2025Safeguarding, Lee2025patent, ISO23793}.

\subsection{MRM-Planning}
\label{subsec:planning}

The \gls{mrm} Planning module is responsible for generating feasible and safe fallback trajectories once a transition into \mrmactive{} mode has been initiated by the \gls{mrm} Handler. In contrast to nominal motion planning, the objective of the planner is not long-term optimal driving performance, but the reliable generation of a safety-oriented maneuver that ensures vehicle controllability and collision avoidance in degraded system states.

Trajectory generation follows a \gls{sbmp} approach formulated in a curvilinear frame $(s,d)$ with respect to $\Gamma$~\cite{Werling2010, Frenetix2024, Kim2025}. \gls{sbmp} is particularly well suited for \gls{mrm} execution on resource-constrained platforms, as the computational complexity can be bounded by limiting the number of trajectory samples~\cite{Moller2026EmbeddedFrenetix}. This allows predictable runtime behavior, which is a key requirement for real-time systems~\cite{Buttazzo2024}.

\begin{figure}[!ht]
    \centering
    \includegraphics{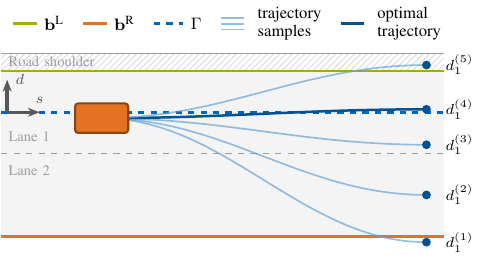}\space{}
    \vspace{-4mm}
    \caption{Sampling-based trajectory generation. Trajectories are sampled across lateral targets $d_1$ spanning from the right boundary $\mathbf{b}^{\mathrm{R}}$ toward the left boundary $\mathbf{b}^{\mathrm{L}}$ and the road shoulder. An optimal trajectory $\xi_k^{\ast}$ is selected from $\mathcal{T}_k$ based on feasibility and cost evaluation.}
    \label{fig:sampling_concept}
\end{figure}

The sampling process spans the drivable corridor defined by the left and right boundaries $\mathbf{b}^{\mathrm{L}}$ and $\mathbf{b}^{\mathrm{R}}$, enabling both in-lane stopping maneuvers and more complex evasive maneuvers towards the road shoulder. An illustration of the sampling principle is shown in \autoref{fig:sampling_concept}.

A candidate trajectory $\xi : [0,\tau_{\mathrm{plan}}] \rightarrow \mathbb{R}^m$ is constructed from a delay-compensated initial state $x_k^0$ and a sampled terminal condition $g(\tau_{\mathrm{plan}})$,
\begin{equation}
    \xi = \mathcal{P}\bigl(x_k^0, g(\tau_{\mathrm{plan}}), \Gamma\bigr),
\end{equation}
where $\mathcal{P}(\cdot)$ denotes the polynomial trajectory generation operator~\cite{Werling2010, Moller2026EmbeddedFrenetix}.

A central aspect of \gls{mrm} planning is the integration of delay compensation into the trajectory generation process. Due to the enforced delay between trajectory generation and execution, newly planned trajectories are applied at a known future time instant. To ensure temporal consistency across successive planning cycles, the initial state of each cycle is adjusted accordingly. If a previous trajectory $\xi_{k-1}$ is available, it is evaluated at $\tau_{\mathrm{dl}}$ and the resulting state is used as the initial state for the next \gls{mrm} planning cycle:
\begin{equation}
    x_k^0 = \xi_{k-1}(\tau_{\mathrm{dl}}).
\end{equation}
If no previous trajectory exists, the initial state is obtained via kinematic extrapolation of the current vehicle state. This delay compensation ensures continuity between consecutive trajectories and decouples planner behavior from platform-dependent execution timing, which is essential for predictable fallback behavior.

After generation, each trajectory candidate is transformed into Cartesian space and evaluated with respect to feasibility constraints, including kinematic limits and collision avoidance. Only trajectories that satisfy all constraints form the feasible set $\mathcal{T}_k^{\mathrm{feas}}$. Among these, the optimal trajectory is selected by minimizing:
\begin{equation}
    \xi_k^{\ast} = \arg\min_{\xi \in \mathcal{T}_k^{\mathrm{feas}}} J(\xi),
\end{equation}
where the cost function prioritizes collision avoidance and adherence to the drivable corridor over comfort-related criteria. This prioritization reflects the safety-driven nature of \gls{mrm} execution, where feasibility and risk minimization dominate over smoothness or efficiency objectives. Continuous replanning allows the system to react to updated \planningInput{} information, such as changes in vehicle state or obstacle predictions.

If no feasible fallback trajectory can be generated within the predefined time budget $\tau_{\mathrm{dl}}$, the planner reports a failure to the \gls{mrm} Handler. The system then escalates according to the fallback execution mechanism described in \autoref{subsec:handlerAndSupervision}, resulting in a controlled \gls{estop} as the final safety measure.

\section{Results \& Discussion}
\label{sec:results}

The evaluation focuses on the ability of the \fallbackSystem{} to reliably generate and execute \glspl{mrm} under degraded or faulty conditions of the \primarySystem{}, while meeting strict timing constraints on resource-constrained embedded hardware. We first describe the experimental setup, including the embedded platform and software environment used for evaluation, as well as the reference \gls{hpc} system. The evaluation is then divided into a qualitative assessment of fallback behavior in representative failure scenarios and a quantitative analysis of runtime behavior.

\subsection{Evaluation Setup}
\label{subsec:evaluationSetup}

\begin{figure*}[!t]
    \centering
    \includegraphics{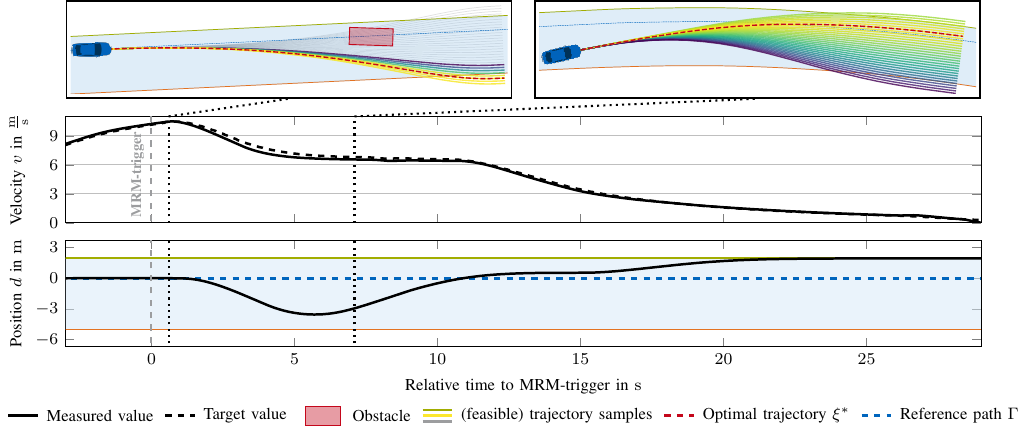}\space{}
    \vspace{-4mm}
    \caption{Qualitative evaluation of a road shoulder \gls{mrm} with obstacle evasion. The upper plots show bird’s-eye views of sampled trajectories during different phases of the maneuver, with infeasible trajectories shown in gray. The lower plots depict the resulting velocity and lateral position over time relative to the \gls{mrm} trigger. The vehicle performs an evasive maneuver to avoid an obstacle, returns to the leftmost lane, and comes to a controlled stop.}
    \label{fig:qualitative_evaluation}
\end{figure*}

Our proposed \fallbackSystem{} is evaluated on an automotive-grade platform designed for safety-critical real-time applications. The implementation is deployed on an NXP\reg~GreenBox~3 development platform that integrates an NXP S32E real-time processor. It supports ISO~26262~\cite{ISO26262} \gls{asil}-D functional safety through the underlying Arm\reg~Cortex-R52 processor capabilities. Our embedded software stack is implemented using the Zephyr \gls{rtos} (version~4.2.99), which provides priority-based preemptive scheduling, bounded interrupt latency, and a configurable kernel footprint. In our evaluation, a single Arm Cortex-R52 core running at \SI{800}{\mega\hertz} is used to execute the complete \fallbackSystem{}. This hardware limitation stems from the Zephyr port for the NXP S32E2 platform, which lacked Symmetric Multiprocessing (SMP) support at the time of development. Furthermore, the available toolchain does not support deploying applications across multiple processing units of the platform, including the remaining Cortex-R52 cores. As a result, the complete \fallbackSystem{} is executed on a single core. The planner is configured with $N_d = 30$ sampled trajectories, a planning horizon of $\tau_{\mathrm{plan}} = \SI{6.0}{\second}$, and $24$ discrete trajectory points per candidate. While this represents a restrictive execution setup, it also renders the presented results particularly conservative. All results are achieved on a minimal hardware configuration, implying that further performance improvements and additional safety functionality can be expected.
In addition to the \gls{rtu}, selected experiments are executed on an \gls{hpc} system that serves as a comparison baseline. The \gls{hpc} is equipped with an AMD Ryzen~7~7840HS processor (\SI{3.8}{\giga\hertz} base clock) and \SI{32}{\giga\byte} of RAM, running a Linux-based operating system.
All evaluations are conducted in closed-loop simulation using the \gls{aw} software stack (version~0.45.1) as the \primarySystem{}.
A publicly available lanelet map of the Shinjuku area (Japan) is used, resulting in left-hand traffic scenarios.

\subsection{Qualitative Evaluation}

The qualitative evaluation investigates the behavior of our \fallbackSystem{} in representative failure scenarios. The objective is to demonstrate that the system can generate feasible, safe, and controllable fallback maneuvers under realistic conditions.
\autoref{fig:qualitative_evaluation} illustrates a scenario in which the ego vehicle approaches a stationary obstacle located in its current lane. To enable reproducible analysis, the \gls{mrm} is triggered externally while the vehicle is still under nominal operation. From this point on, the fallback system takes over and overrides the nominal planner's output.

As described in \autoref{subsec:planning}, the sampling-based planner is not restricted to predefined maneuver primitives. Instead, it can synthesize complex evasive trajectories within the available drivable corridor. In the depicted scenario, an immediate stop in the current lane would no longer be safe due to the short distance to the obstacle. Consequently, our planner initially generates evasive trajectories within the allowed drivable area, steering the vehicle laterally to avoid a collision while simultaneously reducing longitudinal velocity. Infeasible trajectory candidates that would result in a collision are discarded and are visualized in gray in the bird’s-eye view.
After the obstacle has been safely passed, the planner continuously adapts the generated trajectories to guide the vehicle back towards the leftmost lane, consistent with left-hand traffic. Once sufficient clearance is available and the vehicle's velocity has been further reduced, the fallback behavior transitions to a road shoulder stop. In the final phase of the maneuver, the vehicle decelerates to a standstill at the road shoulder, thereby establishing the \gls{mrc}.

The lower plots in Fig.~\ref{fig:qualitative_evaluation} show the longitudinal velocity and lateral position over time. The velocity profile illustrates a continuous and controlled deceleration throughout the maneuver, while the lateral position demonstrates that the vehicle remains within the allowed drivable corridor at all times. The executed trajectories are feasible for the downstream controller, resulting in stable closed-loop tracking without oscillations or discontinuities.

\begin{figure}[!ht]
\centering
\includegraphics{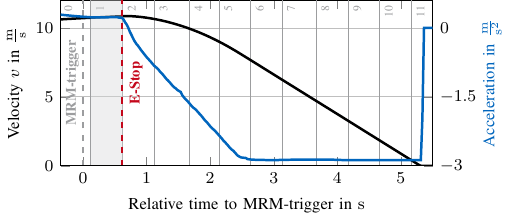}\space{}
    \vspace{-8.0 mm}
\caption{Velocity and acceleration profiles during the escalation from an \gls{mrm} to an \gls{estop}. The \gls{mrm} is triggered at relative time $t=\SI{0}{\second}$. Since no valid trajectory is found in the subsequent \gls{mrm} planning cycle within $\tau_\mathrm{dl}$, the system escalates to a controlled \gls{estop} at $t=\SI{0.62}{\si\second}$. The numbered markers at the top indicate the individual planning cycles.}
\label{fig:emergency_stop}
\end{figure}

In addition to successful \gls{mrm} execution, the \fallbackSystem{} must also handle situations in which no feasible trajectory can be found within the predefined time budget~$\tau_\mathrm{dl}$. \autoref{fig:emergency_stop} shows the temporal evolution of vehicle velocity and longitudinal acceleration during escalation from an active \gls{mrm} to a full \gls{estop}. The \gls{mrm} is triggered at relative time $t=\SI{0}{\second}$. Since no valid trajectory is found within the subsequent planning cycle before the deadline $\tau_\mathrm{dl}$ expires, the system escalates to an \gls{estop} at $t=\SI{0.62}{\second}$.
The delay between the \gls{mrm} trigger and the escalation to an \gls{estop} is a direct consequence of the configured timing parameters and has not been optimized in this evaluation. In particular, the decision latency $\tau_\mathrm{dl}=\SI{400}{\milli\second}$ and the planning frequency represent tunable system parameters that define the trade-off between reaction time and planning robustness. The presented configuration was chosen conservatively to ensure deterministic behavior on the minimal embedded setup. The following \gls{estop} maneuver itself is not generated by the \fallbackSystem{} but is triggered at the system level and executed by the existing trajectory follower (\autoref{fig:methodology}). The resulting deceleration and jerk profiles, therefore, reflect the nominal controller's parameters. Consequently, more aggressive braking maneuvers would be possible, but are not considered in this evaluation.

\subsection{Latency Evaluation and Runtime Profiling}

The quantitative evaluation analyzes the real-time behavior of our \fallbackSystem{}, with a focus on execution time, jitter, and adherence to the configured timing constraints.
We report minimum, maximum, and average execution times, as well as execution-time variability measured by the \gls{mad}, defined as:
\begin{equation}
    J = \frac{1}{n} \sum_{i=1}^{n} \left| T_i - T_{\mathrm{avg}} \right|,
\end{equation}
where $T_i$ denotes the execution time of the $i$-th planning cycle and $T_{\mathrm{avg}}$ the average execution time over $n$ cycles.

\begin{figure}[!t]
    \centering
    \includegraphics{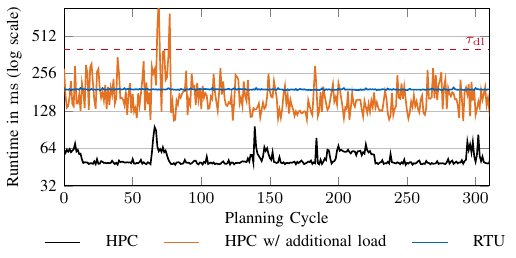}\space{}
    \vspace{-8mm}
    \caption{Runtime of our \gls{mrm} planner over consecutive planning cycles under identical inputs. While the \gls{hpc} shows increased variability, especially under additional load, the \gls{rtu} exhibits stable execution with minimal jitter.}
    \label{fig:timing_analysis_frozen}
\end{figure}

We first evaluate our \gls{mrm} planner under controlled conditions using identical \planningInput{} and \planningContext{} across multiple planning cycles. This isolates the execution behavior from scenario-induced variability and enables analysis of intrinsic runtime determinism and jitter.
\autoref{fig:timing_analysis_frozen} shows the execution times of the \gls{mrm} planning pipeline over consecutive planning cycles together with the configured decision latency threshold $\tau_\mathrm{dl}$.
The results demonstrate highly stable runtime on the \gls{rtu}, with minimal jitter. In contrast, execution on the \gls{hpc} platform is faster in absolute terms, due to its substantially higher computational resources. However, this performance advantage comes at the cost of increased temporal variability, particularly under additional system load, where scheduling and concurrent processes introduce jitter. Table~\ref{tab:benchmark_ms_comparison} complements the runtime analysis by summarizing the execution-time statistics.
\begin{table}[!h]
\centering
\caption{Runtime evaluation under identical input conditions}
\label{tab:benchmark_ms_comparison}
\begin{tabular}{lccc}
\toprule
\textbf{Metric} & \textbf{RTU} & \textbf{HPC} & \textbf{HPC w/ load} \\
\midrule
Min. runtime (\si{\milli\second})        & 187.33 & \textbf{47.11} & 105.75 \\
Max. runtime (\si{\milli\second})        & 196.92 & \textbf{96.03} & 971.90 \\
Avg. runtime (\si{\milli\second})        & 190.28 & \textbf{52.77} & 175.73 \\
\gls{mad} Jitter (\si{\milli\second}) & \textbf{1.12}   & 5.25 & 44.86  \\
\gls{mad} Jitter (\si{\percent})      & \textbf{0.59}   & 9.96  & 25.53  \\
\bottomrule
\end{tabular}
\end{table}
The results confirm that the \gls{rtu} achieves highly deterministic execution behavior, with sub-percent jitter across repeated planning cycles.

\begin{figure}[!b]
    \centering
    \includegraphics{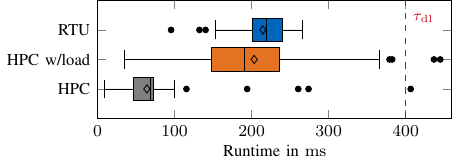}\space{}
    \vspace{-4mm}
    \caption{Closed-loop runtime distribution of the \gls{mrm} planning cycle under varying inputs. The \gls{rtu} shows increased variability compared to static-input execution (\autoref{tab:benchmark_ms_comparison}), while remaining below $\tau_{\mathrm{dl}}$. \gls{hpc}-based executions exhibit higher jitter, especially under additional system load.}
    \label{fig:runtime_closed_loop}
\end{figure}

In contrast to the isolated execution under identical inputs, the closed-loop evaluation exposes the \gls{mrm} planner to continuously changing inputs originating from vehicle motion, obstacle predictions, and supervisor validation. As a result, the runtime of individual planning cycles is not constant by design. The computational effort varies depending on factors such as the number of feasible versus infeasible trajectory candidates, the number of objects considered during collision checking, and the length of trajectories subjected to validation.
\autoref{fig:runtime_closed_loop} illustrates the distribution of planning runtimes under closed-loop operation.
While a larger variance than in the previous\pagebreak{} static-input case is observed, the \gls{rtu} consistently remains below the configured deadline $\tau_{\mathrm{dl}}=\SI{400}{\milli\second}$. With the chosen parametrization (\autoref{subsec:evaluationSetup}), the maximum observed planning runtime on the \gls{rtu} is \SI{265.64}{\milli\second}, with an average runtime of \SI{214.54}{\milli\second}.
This confirms that, despite input-dependent variability, the \gls{mrm} planner execution remains bounded and satisfies the real-time constraint imposed by the \gls{mrm} design (\autoref{fig:mrm_timing}). In contrast, the \gls{hpc}-based execution shows significantly higher jitter, which is further amplified under additional system load.

\section{Conclusion \& Outlook}
\label{sec:conclusion}

This work presented the design, implementation, and evaluation of a real-time capable \fallbackSystem{} for \gls{mrm} execution on embedded hardware. The complete system was deployed on a single Arm Cortex-R52 core of the NXP S32E2 processor running Zephyr \gls{rtos}, thereby demonstrating feasibility on a resource-constrained Safety Island–like platform. This is particularly relevant in the context of increasing system complexity and the growing use of learning-based components, where independent safety layers are essential.
The evaluation comprised both qualitative and quantitative analyses. In closed-loop simulation, the system generated meaningful and safe fallback maneuvers. Quantitative timing measurements showed bounded execution times with minimal jitter on the embedded platform. Even under varying input conditions, the runtime remained below the configured deadline $\tau_{\mathrm{dl}}$, satisfying real-time requirements. A comparison with an \gls{hpc} further highlighted the advantages of an \gls{rtos}-based embedded deployment for safety-critical fallback tasks.
Future work will focus on extending the evaluation to a broader set of scenarios. In addition, a systematic investigation of parallelization strategies and multi-core utilization will be conducted to further reduce runtime and increase planning frequency. Ultimately, the complete system will be deployed and validated on a real vehicle. Our long-term objective is to realize the full architecture shown in \autoref{fig:architecture_conceptual}, for which this work provides essential groundwork.

\section*{Acknowledgment}
\noindent We would like to thank TIER~IV for their collaboration and for contributing to the development of the architectural concept. We further thank Arm\reg~and NXP\reg~for providing access to hardware and for their valuable support and exchange.


\begin{thebibliography}{10}

\bibitem{Stahl2020OnlineVerification}
T.~Stahl, M.~Eicher, J.~Betz, and F.~Diermeyer, ``{Online Verification Concept
  for Autonomous Vehicles – Illustrative Study for a Trajectory Planning
  Module},'' in \emph{IEEE ITSC}, 2020.

\bibitem{Pek2021}
C.~Pek and M.~Althoff, ``{Fail-Safe Motion Planning for Online Verification of
  Autonomous Vehicles Using Convex Optimization},'' \emph{IEEE Transactions on
  Robotics}, 2021.

\bibitem{Moller2025Safeguarding}
K.~Moller, R.~Neher, M.~Seegert, and J.~Betz, ``{Towards Safe Autonomous
  Driving: A Real-Time Safeguarding Concept for Motion Planning Algorithms},''
  in \emph{IEEE ICVES}, 2025.

\bibitem{ISO26262}
{International Organization for Standardization}, ``{ISO 26262:2018 Road
  vehicles -- Functional safety},'' International Organization for
  Standardization, Geneva, Switzerland, 2018.

\bibitem{Moller2026EmbeddedFrenetix}
K.~Moller, G.~J. Tungka, L.~J\"{u}rgens, and J.~Betz, ``{Towards Safe
  Autonomous Driving: A Real-Time Motion Planning Algorithm on Embedded
  Hardware},'' in \emph{IEEE IV}, 2026, accepted.

\bibitem{SAEJ3016}
{SAE International}, ``J3016-{{Taxonomy}} and definitions for terms related to
  driving automation systems for on‑road motor vehicles,'' 2021.

\bibitem{Hanselaar2024}
C.~Hanselaar, E.~Silvas, A.~Terechko, and W.~Heemels, ``{The Safety Shell: An
  Architecture to Handle Functional Insufficiencies in Automated Driving},''
  \emph{IEEE TITS}, 2024.

\bibitem{ISO23793}
{International Organization for Standardization}, ``{{ISO 23793-1}}:2024
  {{Intelligent}} transport systems-{{Minimal}} risk manoeuvre ({{MRM}}) for
  automated driving part 1: {{Framework}}, straight‑stop and in‑lane
  stop.''

\bibitem{ISO21448}
------, ``{{ISO 21448}}:2022 - {{Road}} vehicles - {{Safety}} of the intended
  functionality.''

\bibitem{Kuznietsov2024}
A.~Kuznietsov, B.~Gyevnar, C.~Wang, S.~Peters, and S.~V. Albrecht,
  ``{Explainable AI for Safe and Trustworthy Autonomous Driving: A Systematic
  Review},'' \emph{IEEE TITS}, 2024.

\bibitem{Chib2024}
P.~S. Chib and P.~Singh, ``{Recent Advancements in End-to-End Autonomous
  Driving Using Deep Learning: A Survey},'' \emph{IEEE Transactions on
  Intelligent Vehicles}, 2024.

\bibitem{Genin2023}
D.~Genin, E.~Dietrich, Y.~Kouskoulas, A.~Schmidt, M.~Kobilarov, K.~Katyal,
  S.~Sefati \emph{et~al.}, ``{A Safety Fallback Controller for Improved
  Collision Avoidance},'' in \emph{2023 IEEE ICAA}, 2023.

\bibitem{ShalevShwartz2017}
S.~Shalev-Shwartz, S.~Shammah, and A.~Shashua, ``{On a Formal Model of Safe and
  Scalable Self-driving Cars},'' \emph{arXiv preprint arXiv:1708.06374}, 2017.

\bibitem{Krook2019}
J.~Krook, L.~Svensson, Y.~Li, L.~Feng, and M.~Fabian, ``{Design and Formal
  Verification of a Safe Stop Supervisor for an Automated Vehicle},'' in
  \emph{IEEE ICRA}, 2019.

\bibitem{Winner2018}
H.~Winner, W.~Wachenfeld, and P.~Junietz, ``{Validation and Introduction of
  Automated Driving},'' in \emph{Automotive Systems Engineering II}.\hskip 1em
  plus 0.5em minus 0.4em\relax Springer International Publishing, 2018.

\bibitem{Mandrioli2022}
C.~Mandrioli and M.~Maggio, ``{Testing Self-Adaptive Software With
  Probabilistic Guarantees on Performance Metrics: Extended and Comparative
  Results},'' \emph{IEEE TSE}, 2022.

\bibitem{Hanselaar2022}
C.~Hanselaar, E.~Silvas, A.~Terechko, and W.~Heemels, ``{Detection and
  Mitigation of Functional Insufficiencies in Autonomous Vehicles: The Safety
  Shell},'' in \emph{IEEE ITSC}, 2022.

\bibitem{Yu2019}
J.~Yu and F.~Luo, ``{Fallback Strategy for Level 4+ Automated Driving
  System},'' in \emph{IEEE ITSC}, 2019.

\bibitem{RodriguezArozamena2025}
M.~Rodríguez-Arozamena, J.~Matute, J.~Araluce, J.~Pérez~Rastelli, and
  A.~Zubizarreta, ``{Fault Tolerance and Fallback Strategies in Connected and
  Automated Vehicles: A Review},'' \emph{IEEE OJ-ITS}, 2025.

\bibitem{Arab2025}
A.~Arab, M.~Khaleghi, A.~Partovi, A.~Abbaspour, C.~Shinde, Y.~Mousavi, V.~Azimi
  \emph{et~al.}, ``{High-Resolution Safety Verification for Evasive Obstacle
  Avoidance in Autonomous Vehicles},'' \emph{IEEE Open Journal of Vehicular
  Technology}, 2025.

\bibitem{Svensson2018}
L.~Svensson, L.~Masson, N.~Mohan, E.~Ward, A.~P. Brenden, L.~Feng, and
  M.~Torngren, ``{Safe Stop Trajectory Planning for Highly Automated Vehicles:
  An Optimal Control Problem Formulation},'' in \emph{IEEE Intelligent Vehicles
  Symposium (IV)}, 2018.

\bibitem{Wang2020}
L.~Wang, Z.~Wu, J.~Li, and C.~Stiller, ``{Real-Time Safe Stop Trajectory
  Planning via Multidimensional Hybrid A*-Algorithm},'' in \emph{IEEE ITSC},
  2020.

\bibitem{Tong2022}
K.~Tong, S.~Solmaz, and M.~Horn, ``{A Search-based Motion Planner Utilizing a
  Monitoring Functionality for Initiating Minimal Risk Maneuvers},'' in
  \emph{IEEE ITSC}, 2022.

\bibitem{Werling2010}
M.~Werling, J.~Ziegler, S.~Kammel, and S.~Thrun, ``{Optimal trajectory
  generation for dynamic street scenarios in a Frenet Frame},'' in \emph{IEEE
  International Conference on Robotics and Automation}, 2010.

\bibitem{Frenetix2024}
R.~Trauth, K.~Moller, G.~Würsching, and J.~Betz, ``{FRENETIX: A
  High-Performance and Modular Motion Planning Framework for Autonomous
  Driving},'' \emph{IEEE Access}, 2024.

\bibitem{Kim2025}
M.~Kim, A.~Esquerre-Pourtère, and J.~Park, ``{Robust Real-Time Sampling-Based
  Motion Planner for Autonomous Vehicles in Narrow Environments},'' \emph{IEEE
  TASE}, 2025.

\bibitem{Buttazzo2024}
G.~Buttazzo, \emph{{Hard Real-Time Computing Systems: Predictable Scheduling
  Algorithms and Applications}}.\hskip 1em plus 0.5em minus 0.4em\relax
  Springer Nature, 2024.

\bibitem{Bender2014}
P.~Bender, J.~Ziegler, and C.~Stiller, ``{Lanelets: Efficient map
  representation for autonomous driving},'' in \emph{IEEE Intelligent Vehicles
  Symposium Proceedings}, 2014.

\bibitem{Lee2025patent}
J.~Y. Lee, ``{Method for Automated Driving Minimum Risk Maneuver and Device for
  Automated Driving Minimum Risk Maneuver},'' Patent Application
  US20\,250\,131\,822A1, 2025.

\end{thebibliography}
\end{document}